\ifdefined\XeTeXversion
  \RequirePackage[OT1]{fontenc}
\fi
\documentclass[conference]{IEEEtran}
\ifdefined\XeTeXversion
  \normalfont
\fi
\usepackage{amsmath,booktabs,cite,graphicx,url}
\makeatletter
\newenvironment{nearby}[1]{\par\addvspace{5pt}\noindent\begin{minipage}{\linewidth}\def\@captype{#1}\centering\footnotesize}{\end{minipage}\par\addvspace{5pt}}
\makeatother
\newcommand{\degc}{^{\circ}}
\title{Strategic Planning for Full Clearances\\in Chinese Eight-Ball Billiards\vspace{-6pt}}
\IEEEoverridecommandlockouts
\author{\IEEEauthorblockN{\bfseries Dehan~Yuan\textsuperscript{1}, Yixuan~Li\textsuperscript{2}, Lifan~Mei\textsuperscript{1,*}}
\IEEEauthorblockA{ \textsuperscript{1}Academy of Artificial Intelligence and Advanced Technology, Xi'an Jiaotong-Liverpool University\\[-1pt]
\textsuperscript{2}School of Mathematics and Physics, Xi'an Jiaotong-Liverpool University\\[2pt]
$\{$Dehan.Yuan23, Yixuan.Li2302$\}$@student.xjtlu.edu.cn\\[-1pt]
 Lifan.Mei@xjtlu.edu.cn}%
\thanks{\textsuperscript{*}Corresponding author.}}
\IEEEaftertitletext{\vspace{-20pt}}
\usepackage{comment}
\begin{document}
\maketitle

\begin{abstract}
Clearing a billiard table requires both accurate shot
execution and careful planning of ball order and
cue-ball positioning. In Chinese Eight-Ball (Heyball),
players can pocket the balls in their assigned group
in any order, and the easiest shot is not necessarily
the best choice for completing a clearance. Moreover,
even when the intended ball is successfully pocketed,
small execution errors may alter the final cue-ball
position and affect subsequent shot selection.
We present a decision support system for full-clearance
planning in Heyball and establish a mathematical
framework incorporating shot difficulty assessment,
shot recommendation, execution uncertainty modelling
and clearance strategy scoring. The system employs
physics-based simulation to predict possible cue-ball
positions and evaluates the corresponding continuations
using a weighted scoring method. To reduce computational
cost, we employ rolling-horizon search, search tree
pruning and parallel computation. On a simulated
16-ball layout, four-shot look-ahead achieved a
clearance strategy score of 97.07 points and reduced
search time by 9.50\% compared with three-shot
look-ahead. A case study further demonstrates that
a difference of only 5.08\,mm in cue-ball position
can alter subsequent pocket selections and ball order.
\end{abstract}


%\begin{abstract}
%Billiards has evolved over five centuries into a family of sports played worldwide, including snooker and nine-ball. Chinese Eight-Ball (Heyball) has grown from a local pastime into an international sport. Its simple rules and fast pace appeal to players and spectators. Skilled players can pocket difficult balls or plan ahead to leave easier shots. Beginners can learn to plan by comparing these routes. Nine-ball specifies which ball to hit first. Heyball lets players choose any ball in their group, and small speed errors can change the preferred order. We plan full clearances, estimate their probability of success and recommend a shot for each simulated layout. A rolling-horizon search selects a target, pocket, aiming angle, speed and cue-tip position. We consider three planned speeds and three vertical tip positions without intentional sidespin. We evaluate the strategy through the 8-ball. At each shot, we weight the outcomes of lower, nominal and higher speeds by their probabilities. On one 16-ball layout, four-shot look-ahead yielded a simulated clearance probability of 97.07\%, compared with 96.08\% for three-shot look-ahead, and reduced search time by 9.50\% on the same computer. Two cue-ball positions 5.08\,mm apart led to different recommended pockets on the second shot and different targets on the third.
%\end{abstract}
%\begin{IEEEkeywords}
%Heyball, position play, clearance planning, rolling horizon, physics-based simulation.
%\end{IEEEkeywords}

\linespread{.975}\selectfont

\section{Introduction}

Billiards is a popular recreational sport played in approximately 150 countries worldwide~\cite{oca}. In 2021, the World Confederation of Billiards Sports (WCBS) estimated that more than 200 million people worldwide played billiards at the amateur level~\cite{wcbs}. Billiards is also a highly competitive sport. In 2025, 2,142 players from 128 countries competed in 76 international pool events sanctioned by the World Pool Association (WPA)~\cite{reach}. Over more than five centuries, billiards has evolved into various disciplines, including snooker, nine-ball and Chinese Eight-Ball~\cite{history}. Chinese Eight-Ball, also known as Chinese Pool or Heyball, is a form of pool that originated in China~\cite{icea,ihpa}. Its simple rules and fast pace have attracted a large number of players and spectators~\cite{access}. China alone has more than one million Heyball tables~\cite{ihpa}. Heyball also has considerable commercial value. In 2026, \emph{Henan Daily} reported that the market for Heyball equipment, events, broadcasting and related services was estimated at over CNY~400 billion~\cite{market}.

\begin{figure}[!t]
\centering\footnotesize
\includegraphics[width=.82\linewidth]{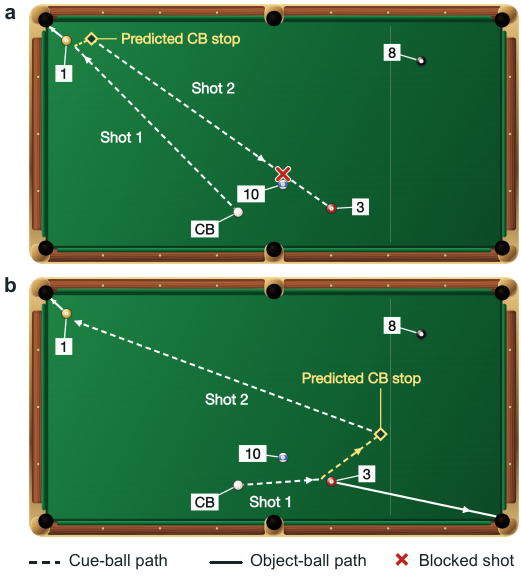}
\caption{Schematic illustration of how shot order affects subsequent shot availability. (a) Potting the easier 1-ball first leaves the 10-ball blocking a direct shot on the 3-ball. (b) Potting the 3-ball first leaves a clear shot on the 1-ball. The easiest shot is therefore not necessarily the best strategic choice. CB denotes the initial cue-ball position. Yellow dashed lines indicate the post-contact cue-ball trajectory, and diamonds mark the predicted stopping positions.}
\label{opening}
\end{figure}

The study of clearance strategies is valuable to billiards players at all skill levels. For professional players, even those capable of executing highly difficult shots, careful planning of the ball order and cue-ball positioning can reduce shot difficulty, minimise execution errors and improve consistency in competition. Learning clearance strategies is equally important for beginners, recreational players and developing athletes. Although mastering advanced shooting techniques often requires years of practice, players can identify more manageable clearance routes within their existing technical abilities by learning to analyse table layouts, select target balls, plan shot sequences and control cue-ball positioning. A systematic study of clearance strategies can therefore provide valuable insights for professional competition, routine practice and youth training.

The rules of different billiards disciplines determine the degree of freedom players have in shot selection. In nine-ball, the cue ball must normally contact the lowest-numbered ball on the table first~\cite{nine}. In Heyball, however, players may choose any remaining ball in their assigned group before playing the 8-ball~\cite{wpa}. Assuming that all seven group balls remain on the table and exactly one is pocketed per shot, there are $7!=5{,}040$ possible ball orders. With six candidate pockets for each ball, the number of combinations increases to $7!\times6^7=1{,}410{,}877{,}440$ before geometric feasibility screening, excluding the 8-ball, aiming angle, shot speed and spin. Furthermore, successive shots in a clearance are interdependent. A player must successfully complete the current shot to continue the visit, while the final cue-ball position directly affects the choices and difficulty of subsequent shots. In Fig.~\ref{opening}(a), the 1-ball lies close to the upper-left corner pocket. Potting it first leaves the cue ball where the 10-ball blocks a direct shot on the 3-ball. In Fig.~\ref{opening}(b), potting the 3-ball first leaves a clear shot on the 1-ball. Moreover, even small deviations from the intended shot speed can alter the final cue-ball position and consequently affect the choice of clearance route. Therefore, the easiest ball to pocket is not necessarily the best choice for completing a clearance. In other words, a locally optimal shot does not necessarily lead to a globally optimal clearance strategy.

To the best of our knowledge, this is the first computational study specifically addressing full-clearance strategy planning in Heyball. We propose a decision support system for clearance planning and establish a mathematical framework for its four main components, namely shot difficulty assessment, shot recommendation, execution uncertainty modelling and clearance strategy scoring. Given an initial table layout, the system jointly considers target selection, ball order, pocket selection, aiming angle, shot speed and cue-tip position. It employs physics-based simulation to predict the resulting table layouts. The model accounts for deviations in speed and aiming direction. The system computes a clearance strategy score by taking
the weighted average of the continuation scores associated
with different execution outcomes. From a computational perspective, we employ several techniques to address the large search space and substantial computational demands of clearance planning, including rolling-horizon search, candidate screening, clustering of similar table layouts, search tree pruning and parallel computation. We further deploy and evaluate the system on cloud computing instances with different hardware configurations to investigate the impact of computational resources on solution time.

\section{Related Work}

Early research on computational billiards primarily focused on shot optimisation and cue-ball positioning. Dussault and Landry~\cite{dussault2006position} employed mathematical optimisation techniques to determine how to pocket an object ball while bringing the cue ball to a desired position for the subsequent shot. Shih \emph{et al.}~\cite{shih2012} further investigated sequential shot planning and proposed a search algorithm based on the maximum tolerance angle. Their approach considers combinations of target balls and pockets, as well as cue-ball positions before and after collisions, to identify shots with greater tolerance to execution errors. In Heyball, Li~\cite{li} investigated shooting techniques, cue-ball control and tactical arrangements from a training perspective and proposed several training methods, including consecutive multi-ball exercises. However, clearance planning in Heyball involves the selection of multiple target balls, the determination of ball order and the interdependence of successive shots. Evaluating individual shot difficulty and optimising local cue-ball positioning alone are insufficient to assess the overall quality of a clearance strategy.

Advances in artificial intelligence and physical simulation have enabled researchers to apply search algorithms to sequential decision-making in billiards. Smith~\cite{smith2006,smith2007} developed PickPocket, a computational billiards player employing probabilistic search and Monte Carlo search to select shots under execution uncertainty. In particular, Monte Carlo search evaluates the resulting table layouts by repeatedly sampling the execution errors associated with each candidate shot. However, the size of the search tree grows exponentially with search depth, and increasing the number of samples further limits the computationally feasible search depth. Archibald \emph{et al.}~\cite{cuecard} subsequently developed CueCard, which improves computational efficiency through clustering of similar table states and parallel computation. CueCard performs a two-level look-ahead search in the early game. In the late game, it conducts a noiseless search from representative successor states to the end of the game, weighting each shot by its estimated success probability. Tang~\cite{tang} proposed a weighted scoring method based on shot distances, pocket selection and cut angles, together with a recursive search for subsequent offensive shots. However, balancing the modelling of execution uncertainty with long-term strategy evaluation under limited computational resources remains a significant challenge. Even when every intended object ball is successfully pocketed, small execution errors may lead to different table layouts and consequently alter subsequent shot selections. It is therefore important to account for execution uncertainty throughout the entire clearance and quantify its impact on the overall quality of the clearance strategy.

In recent years, data mining and machine learning techniques have also been applied to billiards sports analytics. Zhang \emph{et al.}~\cite{zhang2022,zhang2024} collected a large dataset of professional nine-ball matches and employed deep learning techniques for break shot layout prediction, layout generation and similar layout retrieval. Their prediction tasks include determining whether a player can clear the table, whether the player will win the game and how many balls the player can pocket consecutively after the break. However, these studies primarily focus on nine-ball, in which the rules impose strict constraints on the order of first contact. Heyball allows players to freely select target balls within their assigned group, resulting in a substantially larger number of possible ball orders and clearance routes. Furthermore, predicting clearance outcomes from historical match data does not directly provide players with a complete clearance strategy specifying the ball order, pocket selections and shot parameters.

Recent studies have explored the integration of computer vision, reinforcement learning and physical simulation into intelligent billiards assistance systems. Memery \emph{et al.}~\cite{cuetip} developed CueTip, an interactive and explainable pool assistant that combines physical simulation, expert knowledge and natural language interaction to provide shot recommendations and corresponding explanations. Schi{\o}tt \emph{et al.}~\cite{pix} proposed \emph{pix2pockets}, which reconstructs table layouts from single images and employs reinforcement learning and geometric analysis to recommend shot directions and speeds. They also evaluated the ability of different algorithms to complete a full clearance in eight-ball pool. Meng \emph{et al.}~\cite{poolbot} further integrated shot planning with humanoid robot motion control, enabling a simulated robot to perform autonomous locomotion, execute consecutive shots and complete entire racks of pool. However, research specifically addressing full-clearance strategy planning in Heyball remains limited. In particular, integrating shot difficulty assessment,
shot recommendation, execution uncertainty modelling and
clearance strategy scoring into a unified mathematical
framework remains an open research problem.

\section{System Model and Problem Formulation}

\subsection{Heyball Rules and Problem Description}

Heyball is played by two players on a billiard table with six pockets, using a white cue ball and 15 numbered object balls. Each player uses a cue to strike the cue ball, which in turn strikes the object balls to send them into the pockets. Apart from the black 8-ball, the remaining 14 object balls are divided into two groups, namely solids (1--7) and stripes (9--15). The table is initially open after the break,
allowing players to select target balls from either group. Once the groups are determined, each player continues playing as long as they legally pocket a ball from their assigned group. The first player to pocket all the balls in their assigned group and subsequently pocket the 8-ball legally wins the rack. Heyball does not require players to designate a pocket before taking a shot, even when playing the 8-ball~\cite{wpa}.

In this study, we consider the problem of planning a full clearance in a single visit after the break. Given an initial table layout, our system recommends a target ball, an intended pocket, an aiming angle, a shot speed and a cue-tip position for each shot. We consider three speed settings (soft, medium and firm) and three vertical cue-tip positions (low, centre and high). To simplify shot execution and make the recommendations more accessible to recreational players, we exclude intentional sidespin. For strategy evaluation, a shot is considered successful if the intended target ball is legally pocketed in the specified pocket. Our objective is to determine a clearance strategy that maximises the overall clearance strategy score.

\subsection{Table Coordinate System}

We establish a two-dimensional Cartesian coordinate system to describe the positions of the balls and the aiming direction, as illustrated in Fig.~\ref{coordinates}. The upper-left corner of the playing area is defined as the origin $O=(0,0)$, with the positive $x$-axis pointing to the right and the positive $y$-axis pointing downwards. The centres of the cue ball (CB) and object ball $i$ are represented by $(x_c,y_c)$ and $(x_i,y_i)$, respectively. All positions are measured in millimetres. The aiming angle $\theta$ is measured clockwise from the positive $x$-axis.

\begin{nearby}{figure}
\includegraphics[width=\linewidth]{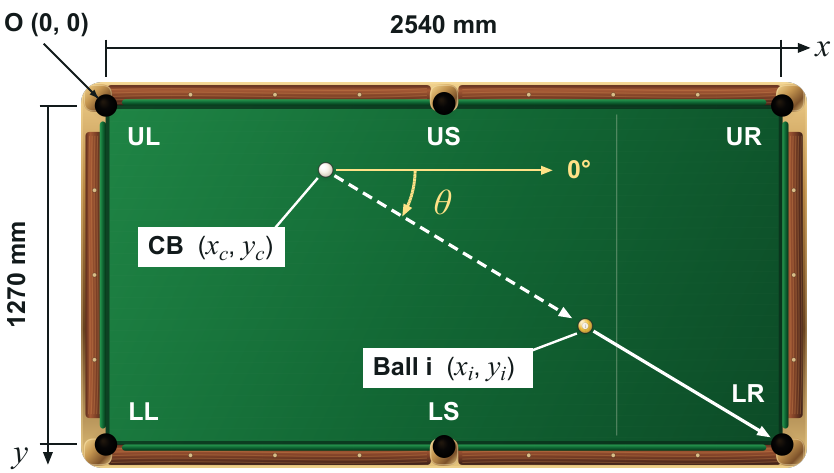}
\caption{Table coordinate system and aiming angle. Pocket codes combine upper or lower (U/L) with left, side or right (L/S/R).}
\label{coordinates}
\end{nearby}

\subsection{Table States, Shots and Strategies}

\subsubsection{Table State}

A table state describes the configuration of the table when all balls are at rest. It records the identities and positions of the remaining balls and the current group assignment. We represent a table state $s$ as
\begin{equation}
 s=(\mathcal B,g),\qquad
 \mathcal B=\{(i,x_i,y_i)\mid i\in I\},
 \label{state}
\end{equation}
where $I$ denotes the set of ball indices remaining on the table. The cue ball is indexed by 0, with $(x_0,y_0)=(x_c,y_c)$, and each object ball is indexed by its number. The variable $g$ indicates whether the table is open or the player has been assigned solids or stripes. The initial table state after the break is denoted by $s_0$.

\subsubsection{Shot}

A shot specifies how a player strikes the cue ball to pocket an intended object ball. We represent a shot by an action $a$ consisting of five parameters:
\begin{equation}
 a=(i,p,\theta,v,h),
 \label{action}
\end{equation}
where $i$ denotes the target ball, $p$ the intended pocket, $\theta$ the aiming angle, $v$ the planned initial speed of the cue ball and $h$ the vertical cue-tip position. Let $\mathcal A(s)$ denote the set of feasible shots available at state $s$.

For example, the action
\begin{equation*}
 a=(15,\mathrm{UR},340.30\degc,1.20,\mathrm{High})
\end{equation*}
represents a shot aimed at pocketing the 15-ball in the upper-right corner pocket, with an aiming angle of $340.30\degc$, an initial cue-ball speed of $1.20$\,m/s and a high cue-tip position.

\subsubsection{Clearance Strategy}

A clearance strategy determines which shot to take at each stage of a clearance. In the absence of execution errors, a clearance route can be represented by a predetermined sequence of shots. In practice, however, small deviations in shot execution may result in different table states and require adjustments to subsequent shots. We therefore define a clearance strategy as a policy $\pi$ that assigns a feasible shot to each reachable decision state:
\begin{equation}
 a=\pi(s),\qquad a\in\mathcal A(s).
 \label{policy}
\end{equation}

Under the same strategy, different execution outcomes may lead to different shot sequences. This formulation allows the planner to adapt its recommendations to the resulting table layout throughout the clearance.

\subsection{Physical Simulation and Cue-Ball Position Prediction}

An important aspect of clearance planning is predicting where the cue ball will come to rest after each shot. The final position of the cue ball directly affects the accessibility of the remaining object balls, the available shot directions and the difficulty of subsequent shots. Even when the same target ball is pocketed in the same pocket, different combinations of shot speed and cue-tip position may produce substantially different cue-ball trajectories and final positions.

We employ an event-driven physics simulator to predict the resulting table layout. The simulator accounts for the initial translational and rotational velocities of the cue ball, sliding and rolling friction between the balls and the cloth, ball--ball collisions, ball--cushion collisions and energy dissipation during motion and impact. Given a table state and a set of shot parameters, the simulator computes the trajectories of the balls until all remaining balls come to rest.

For each simulated shot, we record the pocketed balls and the final positions of all remaining balls. When the cue ball remains on the table, its predicted final position is denoted by
\begin{equation}
 \mathbf{x}'_c=(x'_c,y'_c).
 \label{cueposition}
\end{equation}

The vertical cue-tip position determines the initial spin ratio, defined as the signed ratio of rotational surface speed to translational speed. A ratio of one corresponds to pure rolling, while negative values indicate backspin.

\begin{nearby}{table}
\caption{Simulator settings shared by planning and replay}
\label{parameters}
\setlength{\tabcolsep}{2pt}
\begin{tabular*}{\linewidth}{@{\extracolsep{\fill}}lr@{}}
\toprule
Parameter & Setting\\
\midrule
Playing area (mm) & $2540\times1270$\\
Ball diameter (mm), mass (kg) & 57.15, 0.163\\
Corner and side pocket widths (mm) & 84, 86\\
Gravitational acceleration (m/s$^2$) & 9.81\\
Coefficients of restitution (ball--ball, ball--cushion) & 0.965, 0.818\\
Friction coefficients (ball--ball, ball--cushion) & 0.06, 0.14\\
Sliding, rolling and spin friction & 0.21, 0.012, 0.044\\
Slip threshold for pure rolling (m/s) & 0.018\\
Initial cue-ball speed (m/s), soft to firm & 1.20, 2.00, 2.80\\
Initial spin ratios (low, centre, high) & $-1.28$, 0, 1.85\\
\bottomrule
\end{tabular*}
\end{nearby}

The planner and the web-based replay system share the same physics simulator, which uses SI units internally. The principal physical parameters and simulator settings are summarised in Table~\ref{parameters}. Further details of the motion and collision models can be found in~\cite{leckie2005motion,leckie2006collisions,mathavan2010}.

\subsection{Execution Uncertainty}

In practice, players may not execute a shot exactly as intended. Even small deviations in shot speed or aiming direction can alter the final position of the cue ball and affect subsequent shot selections. We consider two sources of execution uncertainty, namely speed variation and angular deviation.

\subsubsection{Speed Variation}

Let $L_h(v)$ denote the distance that the cue ball would travel unobstructed at an initial speed $v$ and a vertical cue-tip position $h$. We model speed variation through the corresponding deviation $\varepsilon$ in the unobstructed travel distance. We assume that $\varepsilon$ follows a zero-mean Gaussian distribution:
\begin{equation}
 \varepsilon\sim\mathcal N(0,\sigma^2),\qquad
 \sigma=\frac{D}{6}c_vb_h,
 \label{speederror}
\end{equation}
where $D$ is the ball diameter, $c_v$ is the speed-dependent factor and $b_h$ is the cue-tip position factor. The soft, medium and firm speed settings correspond to $c_v=8,14,22$, respectively. The low, centre and high cue-tip positions correspond to $b_h=1.25,1,1.15$, respectively.

\begin{nearby}{figure}
\includegraphics[width=.94\linewidth]{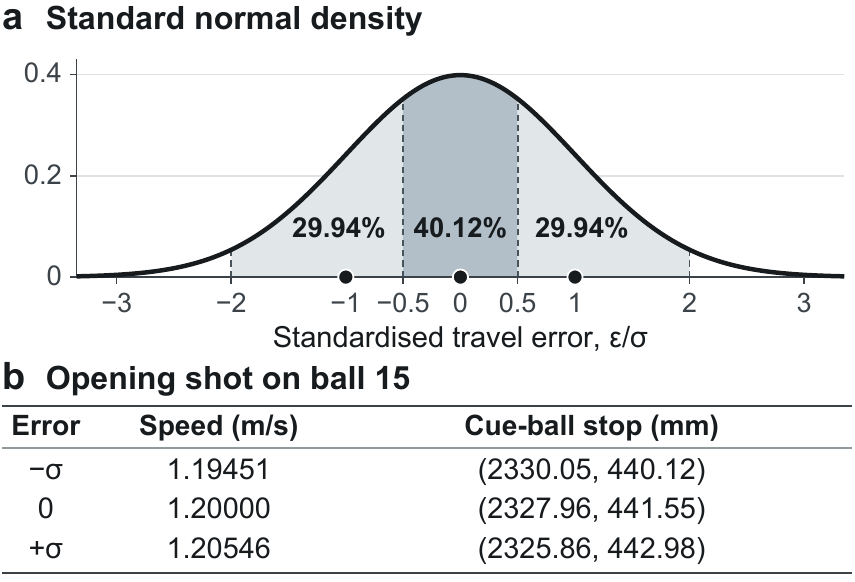}
\caption{Discretisation of execution errors. (a) Standard normal density of $\varepsilon/\sigma$ before truncation. Dots indicate representative errors and percentages indicate the corresponding normalised weights. (b) Initial cue-ball speeds and predicted final positions.}
\label{error}
\end{nearby}

To reduce the computational cost of evaluating continuous execution errors, we truncate the distribution to $|\varepsilon|\leq2\sigma$, retaining 95.45\% of the original distribution. We then divide the truncated distribution into three intervals using the standardised boundaries
\begin{equation*}
 (e_0,e_1,e_2,e_3)=(-2,-0.5,0.5,2).
\end{equation*}

We introduce an outcome index $z\in\{-1,0,+1\}$ to represent three possible execution outcomes. The corresponding travel deviations are $-\sigma$, $0$ and $+\sigma$, representing cue-ball speeds below, equal to and above the planned speed, respectively.

Let $\Phi$ denote the standard normal cumulative distribution function. For each interval $j=0,1,2$, with $z=j-1$, the associated weight is calculated as
\begin{equation}
 w_z=\frac{\Phi(e_{j+1})-\Phi(e_j)}
 {\Phi(2)-\Phi(-2)}.
 \label{weights}
\end{equation}

The resulting weights are approximately 0.2994, 0.4012 and 0.2994, respectively. For each outcome $z$, the corresponding initial cue-ball speed $v_z$ is obtained by solving
\begin{equation}
 L_h(v_z)=\max\{0,L_h(v)+z\sigma\}
 \label{actualspeed}
\end{equation}
using the bisection method.

For example, for a soft shot on the 15-ball with a high cue-tip position, $\sigma=87.63$\,mm. As illustrated in Fig.~\ref{error}(b), the three initial cue-ball speeds result in three different final positions after the cue ball makes contact with the 15-ball and the cushion. The distance between the two extreme positions is 5.08\,mm.

\subsubsection{Angular Deviation}

Let $\theta$ denote the planned aiming angle and $\theta_{\rm act}$ the actual aiming angle. We model angular deviation as
\begin{equation}
 \theta_{\rm act}=\theta+\varepsilon_\theta,\qquad
 \varepsilon_\theta\sim\mathcal N(0,\sigma_\theta^2),
 \label{angularerror}
\end{equation}
where $\sigma_\theta$ is the standard deviation of the angular error in degrees. An angular deviation can alter the point of contact between the cue ball and the target ball and may cause the target ball to miss the intended pocket.
\subsubsection{State Transition}

Given a table state $s$, a planned shot $a$, a speed outcome $z$ and an angular deviation $\varepsilon_\theta$, the physics simulator $T$ determines the resulting state:
\begin{equation}
 s'=T(s,a,z,\varepsilon_\theta).
 \label{transition}
\end{equation}
A failed shot or a legally completed clearance
leads to a terminal state.

Different execution outcomes may produce different final cue-ball positions and consequently different successor states. For a given candidate shot, the planner predicts these positions and evaluates the subsequent shots available from each resulting layout.

When the angular deviation is zero, the three successor states are given by
\begin{equation}
 s'_z=T(s,a,z,0),\qquad z\in\{-1,0,+1\}.
 \label{speedtransition}
\end{equation}

We assume independent execution errors on successive shots. The nominal route corresponds to $z=0$ and $\varepsilon_\theta=0$ throughout the clearance.

\subsection{Shot and Strategy Evaluation}

\subsubsection{Shot Playability Score}

The difficulty of an individual shot depends on several geometric factors. We consider three factors, namely the cut angle $\alpha$, the cue-to-target distance $d_1$ and the target-to-pocket distance $d_2$. The cut angle is the angle between the direction of the incoming cue ball and the line of centres at impact. Both distances are measured from centre to centre.

Let $f_\alpha$ and $f_d$ denote the angle and distance scoring functions, respectively. The three component scores are
\begin{equation*}
 q_1=f_\alpha(\alpha),\quad
 q_2=f_d(d_1),\quad
 q_3=f_d(d_2).
\end{equation*}

We define the playability score of a shot $a$ at state $s$ as
\begin{equation}
 S(s,a)=\sum_{r=1}^{3}\lambda_rq_r(s,a),
 \qquad \sum_{r=1}^{3}\lambda_r=1,
 \label{play}
\end{equation}
where $\lambda_r$ denotes the weight assigned to component $r$. We use equal weights for the three components. The playability score ranges from 0 to 100, with higher scores indicating easier shots.

\begin{table}[!ht]
\centering\footnotesize
\caption{Playability scales for direct shots}
\label{knots}
\setlength{\tabcolsep}{2pt}
\begin{tabular*}{\linewidth}{@{\extracolsep{\fill}}lrrrrrrr@{}}
\toprule
Cut angle (degrees)&0&15&30&45&60&75&\\
Angle points&100&90&75&50&25&0&\\
\midrule
Distance (cm)&0&30&60&100&150&200&280\\
Distance points&100&95&85&70&50&25&0\\
\bottomrule
\end{tabular*}
\end{table}

\begin{figure*}[t]
\centering
\includegraphics[width=\textwidth]{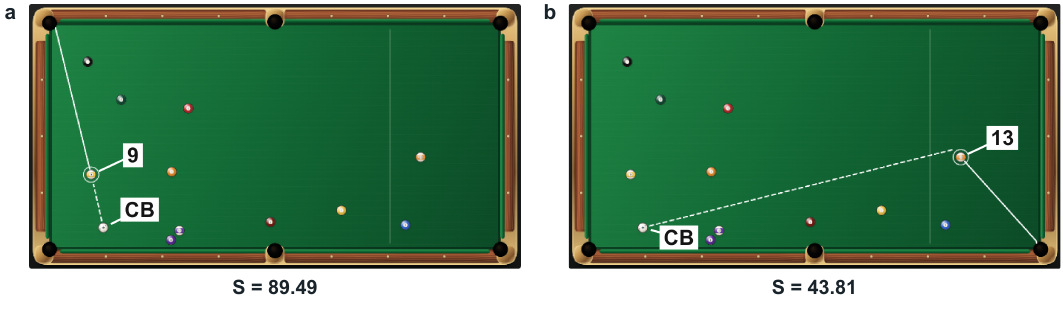}
\caption{Two candidate shots for the fifth shot after nominal execution of the first two shots, a faster third shot and a slower fourth shot. Both candidates use a firm centre-ball hit. The 13-ball is closer to its intended pocket but requires a longer cue-ball path and a larger cut angle.}
\label{shots}
\end{figure*}

We interpolate linearly between the entries in Table~\ref{knots} and assign zero points to values beyond the upper limit of each scale. In Fig.~\ref{shots}, the 9-ball requires a cut angle of $1.16\degc$ at a cue-to-target distance of 30.59\,cm. For the 13-ball, the corresponding angle and distance are $65.28\degc$ and 183.09\,cm, respectively. The shorter target-to-pocket distance of the 13-ball (68.56 versus 88.16\,cm) only partly offsets these differences. The resulting playability scores are 89.49 points for the 9-ball and 43.81 points for the 13-ball.

\subsubsection{Clearance Strategy Score}

An important consideration in clearance planning is the sensitivity of subsequent shots to deviations in the final cue-ball position. A shot that leaves the cue ball in a favourable position under nominal execution may require considerable precision. A small deviation from the intended position may obstruct the next shot or substantially increase its difficulty. An alternative shot may provide several favourable cue-ball positions across different execution outcomes.

We therefore evaluate each candidate shot by considering the predicted cue-ball positions and the corresponding continuation scores. Accounting for execution uncertainty may change the preferred shot speed, cue-tip position, intended pocket, target ball or subsequent ball order.

Let $C_\pi(s)$ denote the clearance strategy score obtained by following strategy $\pi$ from state $s$. A successful clearance receives 100 points. A failed shot or a state with no retained continuation receives zero points. At a non-terminal state, the strategy score is calculated recursively as the weighted sum of the continuation scores associated with the possible execution outcomes.

For joint evaluation of speed and angular deviations, let $m$ denote the angular sample index, $\eta_m$ the corresponding angular offset and $w_{zm}$ the joint weight associated with speed outcome $z$ and angular sample $m$. The weights satisfy
\begin{equation*}
 w_{zm}\geq0,\qquad
 \sum_{z=-1}^{1}\sum_m w_{zm}=1.
\end{equation*}

For the successor state
\begin{equation*}
 s'_{zm}=T(s,\pi(s),z,\eta_m),
\end{equation*}
the clearance strategy score at a non-terminal state is
\begin{equation}
 C_\pi(s)=\sum_{z=-1}^{1}\sum_m
 w_{zm}C_\pi(s'_{zm}).
 \label{jointvalue}
\end{equation}

When the angular deviation is zero, the recursive evaluation reduces to
\begin{equation}
 C_\pi(s)=
 \begin{cases}
 100 & \text{legal clearance},\\
 0 & \text{failure or no continuation},\\
 \displaystyle\sum_{z=-1}^{1}w_zC_\pi(s'_z)
 & \text{otherwise}.
 \end{cases}
 \label{value}
\end{equation}

The overall clearance strategy score is given by
\begin{equation}
 C=C_\pi(s_0),\qquad 0\leq C\leq100.
 \label{totalscore}
\end{equation}

The playability score $S(s,a)$ measures the geometric difficulty of an individual shot and guides candidate selection. The clearance strategy score $C_\pi(s)$ evaluates the entire strategy, accounting for the different layouts that may arise throughout the clearance. Only the execution outcomes of the selected shot enter the weighted sum in~(\ref{value}).

\subsection{Optimisation Problem}

Given an initial table state $s_0$, our objective is to determine a feasible clearance strategy that maximises the overall clearance strategy score.

For a candidate shot $a$ at state $s$, let $Q_\pi(s,a)$ denote the score obtained by executing $a$ and subsequently following strategy $\pi$. Considering the possible execution outcomes, we have
\begin{equation}
 Q_\pi(s,a)=
 \sum_{z=-1}^{1}\sum_m
 w_{zm}C_\pi\bigl(T(s,a,z,\eta_m)\bigr).
 \label{actionvalue}
\end{equation}

Each successor state contains the predicted positions of the remaining balls, including the cue ball whenever it remains on the table. Equation~(\ref{actionvalue}) allows candidate shots to be compared according to the quality of their continuations across different execution outcomes.

Let $\Pi$ denote the set of feasible clearance strategies satisfying the game rules, physical constraints and prescribed shot parameter ranges. The clearance planning problem is formulated as
\begin{equation}
 \pi^*\in
 \underset{\pi\in\Pi}{\operatorname{arg\,max}}
 \;C_\pi(s_0),
 \label{optimisation}
\end{equation}
where $\pi^*$ denotes an optimal clearance strategy.

Solving~(\ref{optimisation}) is computationally challenging because of the large number of candidate shots and the multiple successor states associated with each shot. The number of possible shot sequences and execution outcomes grows rapidly with the number of remaining balls. We therefore develop a heuristic rolling-horizon planning algorithm to obtain high-scoring feasible strategies within a practical computational budget.

Table~\ref{symbols} summarises the principal notation used in the system model and planning algorithm.

\begin{table}[!ht]
\centering\footnotesize
\caption{Notation for the system model and strategy planning algorithm}
\label{symbols}
\setlength{\tabcolsep}{3pt}
\renewcommand{\arraystretch}{1.01}
\begin{tabular}{@{}p{.226\linewidth}p{.735\linewidth}@{}}
\toprule
Symbol & Definition and units\\
\midrule
$O,x,y$ & Origin and Cartesian coordinates (mm)\\
$(x_c,y_c)$ & Cue-ball centre (mm)\\
$(x_i,y_i)$ & Centre of object ball $i$ (mm)\\
$\mathbf{x}'_c$ & Predicted final cue-ball position (mm)\\
$I,\mathcal B,g$ & Remaining ball indices, ball configuration and group assignment\\
$s,s_0,s'$ & Current, initial and resulting table states\\
$s'_z,s'_{zm}$ & Successor states under speed and joint execution outcomes\\
$a,\mathcal A(s)$ & Shot and set of feasible shots\\
$\pi,\Pi,\pi^*$ & Strategy, feasible strategy set and optimal strategy\\
$T$ & Simulated state transition\\
$i,p,\theta$ & Target ball, intended pocket and aiming angle (degrees)\\
$\theta_{\rm act}$ & Actual aiming angle (degrees)\\
$\varepsilon_\theta,\sigma_\theta$ & Angular error and its standard deviation (degrees)\\
$v,h$ & Planned initial speed (m/s) and vertical cue-tip position\\
$D,L_h(v)$ & Ball diameter and unobstructed travel distance (mm)\\
$c_v,b_h$ & Speed and cue-tip position factors\\
$\varepsilon,\sigma$ & Travel error and its standard deviation (mm)\\
$z,w_z,v_z$ & Speed outcome index, weight and initial speed (m/s)\\
$m,\eta_m,w_{zm}$ & Angular sample index, offset (degrees) and joint weight\\
$j,e_j,\Phi$ & Interval index, standardised boundary and standard normal cumulative distribution function\\
$\alpha,d_1,d_2$ & Cut angle (degrees), cue-to-target and target-to-pocket distances (cm)\\
$f_\alpha,f_d$ & Angle and distance scoring functions\\
$q_r,\lambda_r$ & Component score and corresponding weight\\
$S(s,a)$ & Shot playability score (points)\\
$C_\pi(s),C$ & Clearance strategy score at state $s$ and at the initial layout (points)\\
$Q_\pi(s,a)$ & Candidate shot score under continuation strategy $\pi$ (points)\\
$\mathbf x_i,\mathbf P_\delta,\mathbf x_*$ & Target centre, pocket sample and ghost-ball centre (mm)\\
$\delta,k,U_k$ & Pocket offset (mm), look-ahead depth and window value\\
$c,u$ & Total weights of completed and unresolved branches\\
\bottomrule
\end{tabular}
\end{table}

\section{Strategy Planning Algorithm}

To solve the optimisation problem formulated in~(\ref{optimisation}), we develop a rolling-horizon planning algorithm that combines candidate shot generation, physical simulation, recursive strategy evaluation and computational acceleration. The algorithm searches for high-scoring clearance strategies by selectively exploring the available shots and their possible execution outcomes. The use of heuristic screening and limited look-ahead reduces computational cost but does not guarantee global optimality.

\subsection{Candidate Generation and Search Tree}

For a given table state, the planner first identifies the available target balls and candidate pockets according to the game rules. For each ball--pocket pair, we consider seven lateral offsets
\begin{equation*}
 \delta\in\{0,\pm8,\pm16,\pm24\}\,\mathrm{mm}
\end{equation*}
from the target-to-pocket line. Let $\mathbf P_\delta$ denote the corresponding pocket sample and $\mathbf x_i$ the centre of target ball $i$.

To direct the target ball towards $\mathbf P_\delta$, we determine the ghost-ball centre $\mathbf x_*$ by placing it one ball diameter behind the target centre along the line to the pocket sample:
\begin{equation}
 \mathbf x_*=\mathbf x_i-D
 \frac{\mathbf P_\delta-\mathbf x_i}
 {\|\mathbf P_\delta-\mathbf x_i\|},
 \label{ghost}
\end{equation}
where $\|\cdot\|$ denotes the Euclidean norm. The aiming direction is determined by the line connecting the cue-ball centre to $\mathbf x_*$, and the aiming angle is rounded to the nearest $0.01\degc$.

For the initial 16-ball layout, both groups are available. Combining 14 target balls, six pockets, seven pocket offsets, three speed settings and three cue-tip positions gives
\begin{equation}
 14\times6\times7\times3\times3=5{,}292
 \label{candidatecount}
\end{equation}
candidate first shots before geometric screening.

The planner excludes candidates with excessive cut angles or obstructed paths and evaluates the remaining candidates using the physics simulator. A candidate that fails under nominal execution is discarded. For each retained candidate, the simulator evaluates the alternative execution outcomes and predicts the corresponding final cue-ball positions and table layouts.

The resulting search tree contains two types of branches. Decision branches represent alternative shots available to the planner, while execution branches represent different outcomes of a selected shot. The planner can select a shot but cannot control which execution outcome occurs.

With zero angular error, each selected shot has three representative speed outcomes. A strategy consisting of eight consecutive shots can therefore generate up to $3^8=6{,}561$ execution outcome sequences, even before accounting for the alternative shots considered during the search.

If direct shots yield no continuation, the planner can reconsider candidates flagged for additional contacts, including incidental cushion contact. Such candidates receive five points for ranking purposes. Explicit planning of bank shots and combination shots would require an extended candidate generation procedure.

On layout A, 446 of the 588 candidate aiming directions exceed the $80\degc$ cut-angle limit, and obstructions exclude another 21. The remaining 121 directions yield 1,089 trials at the planned speeds. We evaluate both speed deviations for each of the 281 feasible shots, resulting in $1{,}089+2(281)=1{,}651$ simulations. Six of the nine combinations of speed and cue-tip position are feasible at the selected offset.

\begin{figure*}[p]
\centering
\includegraphics[width=\textwidth]{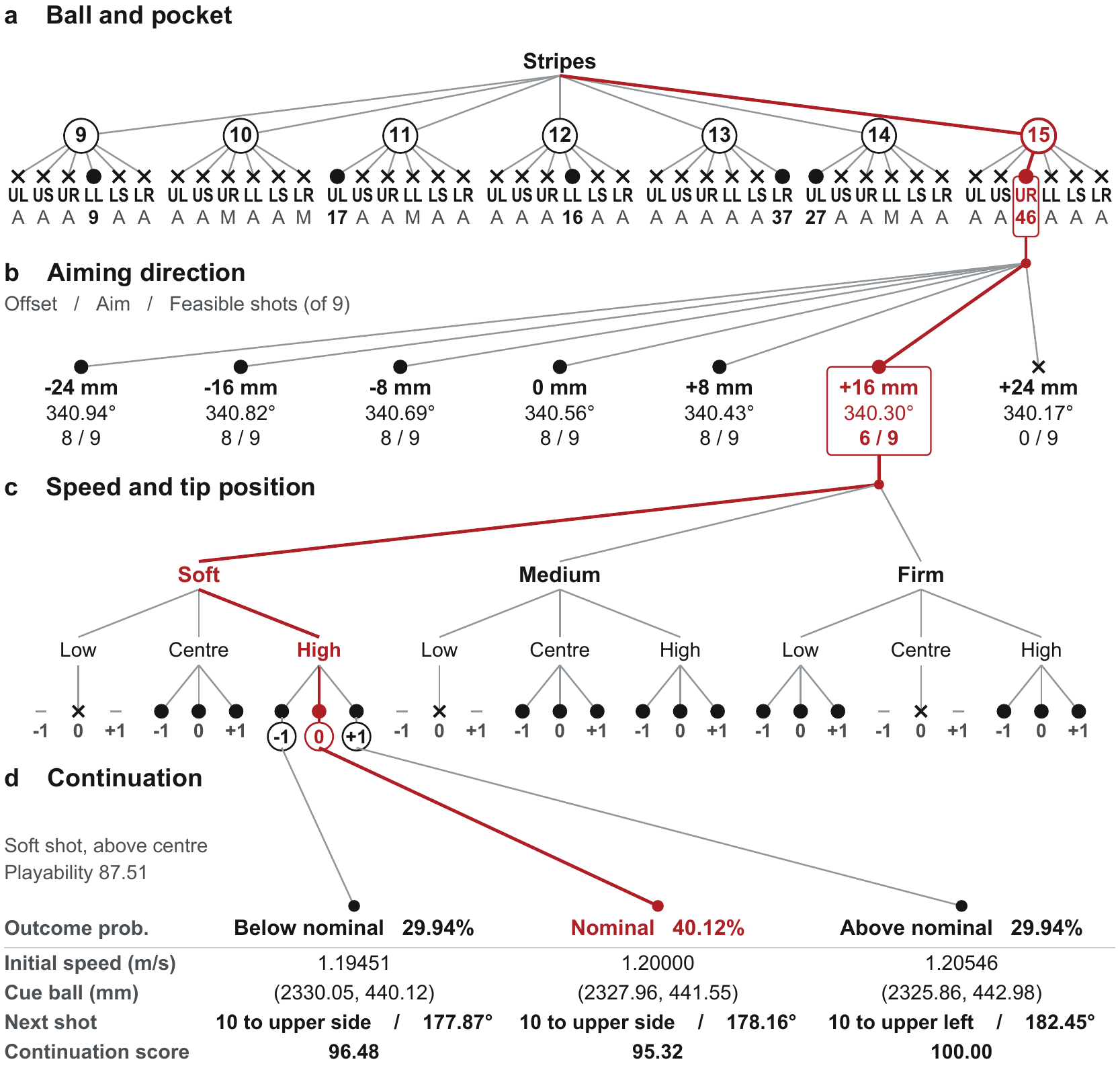}
\caption{The stripes branch of the first-shot search on layout A. The planner evaluates both groups. The selected shot sends the 15-ball to the upper-right corner pocket (UR) with a $+16$\,mm offset, a soft speed setting and a high cue-tip position. Red indicates the selected shot and its nominal outcome. Panel (d) shows the predicted cue-ball positions, execution weights and continuation scores at zero angular error.}
\label{tree}

\begin{minipage}[t]{.45\textwidth}
\vspace{0pt}
\begin{nearby}{table}
\caption{Key to the search tree}
\label{key}
\setlength{\tabcolsep}{2pt}
\begin{tabular}{@{}lp{.71\linewidth}@{}}
\toprule
Mark & Meaning\\
\midrule
UL, US, UR & Upper left corner, upper side, upper right corner\\
LL, LS, LR & Lower left corner, lower side, lower right corner\\
$\times$, dot & Failed or passed the test at that level\\
A & Excessive cut angle\\
M & No feasible shot at the planned speed\\
Count & Number of feasible shots at the planned speeds\\
Dash & Speed variation omitted after nominal failure\\
$-1,0,+1$ & Speed below, equal to or above the planned speed\\
Red & Selected action and its nominal outcome\\
\bottomrule
\end{tabular}
\end{nearby}
\end{minipage}
\hfill
\begin{minipage}[t]{.51\textwidth}
\vspace{6pt}
\normalsize

As shown in Fig.~\ref{tree}(d), the same planned shot produces three different cue-ball positions. The corresponding continuation scores are 96.48, 95.32 and 100 points. The nominal outcome has a weight of 0.4012, while each of the other two outcomes has a weight of 0.2994. Applying~(\ref{value}) gives
\begin{align*}
 C&\approx0.2994\times96.48\\
  &\quad+0.4012\times95.32\\
  &\quad+0.2994\times100\\
  &\approx97.07\ \text{points}.
\end{align*}

\end{minipage}
\end{figure*}

Figure~\ref{tree} illustrates the search process for the first shot on layout A. Table~\ref{key} summarises the notation used in the search tree.

\subsection{Rolling-Horizon Planning}

An exhaustive search over all possible clearance strategies is computationally expensive because each candidate shot may generate multiple successor states. To limit the search depth at each decision, we adopt a rolling-horizon planning approach based on the receding-horizon principle~\cite{mayne2000mpc}.

Let $k$ denote the number of shots considered within a search window. At each decision state, the planner evaluates candidate shots and their continuations over the next $k$ shots and commits to the first shot of the selected plan. The search window subsequently advances by one shot, and the planner repeats the procedure from each resulting table state.

\begin{figure*}[t]
\centering
\includegraphics[width=.93\textwidth]{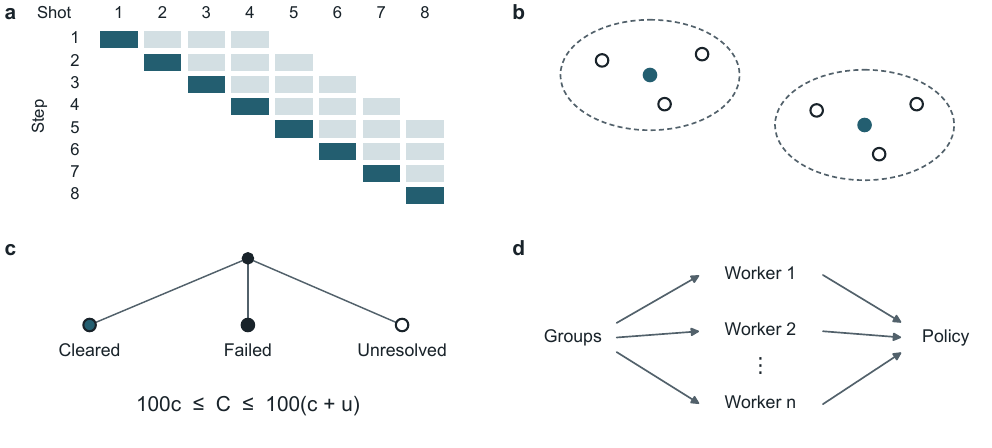}
\caption{Rolling-horizon planning and computational acceleration. (a) A four-shot search window advances after each shot. Dark blocks indicate committed shots and light blocks indicate look-ahead shots. (b) Similar table layouts share candidate ball--pocket pairs. (c) The weights of completed and unresolved branches determine the bounds on the clearance strategy score. (d) Worker processes evaluate groups of candidate shots in parallel.}
\label{window}
\end{figure*}

For example, when $k=4$, the planner initially considers shots 1--4. After the first shot, it considers shots 2--5 from each resulting layout, followed by shots 3--6, and so forth, as illustrated in Fig.~\ref{window}(a). The window contracts when fewer than $k$ shots remain.

The use of a rolling horizon allows the planner to adjust subsequent shot selections according to the predicted cue-ball positions. Different execution outcomes of the same shot may therefore lead to different choices of target ball, pocket, shot speed and cue-tip position.

We define the window value $U_k(s,a)$ as the total weight of execution branches that either complete the clearance within $k$ shots or successfully complete all $k$ shots with balls still to play. The window value is calculated using the execution weights defined in~(\ref{weights}).

The window value and the clearance strategy score serve different purposes. For example, a sequence of four successful shots with no feasible fifth shot contributes its full weight to the four-shot window value but contributes zero points to the complete clearance strategy score. We therefore evaluate the resulting strategy recursively through the final 8-ball using~(\ref{value}).

During candidate selection, the planner gives priority to unflagged shots and considers the playability score, the combined weight of successful execution outcomes and the nominal final cue-ball position. For both search horizons, we set the beam parameter to three and the candidate count multiplier to one. The initial candidate list includes up to four unflagged shots per target ball.

Within each search window, the planner initially evaluates up to 12 candidates and may expand the candidate set to 36. It retains the two highest-ranked candidates and may include an additional reserve candidate or a candidate obtained from a similar table state. A wider search can evaluate up to 72 candidates and retain four.

\subsection{Computational Acceleration}

To further reduce the computational cost of clearance planning, we employ three complementary techniques, namely clustering of similar table states, search tree pruning and parallel evaluation.

\subsubsection{Clustering of Similar Table States}

Different execution outcomes may produce similar table layouts, particularly when the cue ball comes to rest at nearby positions. Such layouts may share feasible target balls and pockets. We exploit this similarity to reduce repeated candidate generation.

We first group table states according to the remaining balls and group assignment. Within each group, we apply $k$-means clustering~\cite{macqueen1967} to normalised cue-ball coordinates, visibility, cut geometry and clearance margins. Here, $k$ in $k$-means denotes the number of clusters and is independent of the look-ahead depth.

We initialise up to four clusters using farthest-first traversal and perform at most 12 iterations. For each cluster, a representative layout near its centroid provides a candidate ball--pocket pair, as illustrated in Fig.~\ref{window}(b). The planner tests the candidate and evaluates the continuation separately for each layout, preserving differences in the resulting shot parameters and strategy scores.

\subsubsection{Search Tree Pruning}

We evaluate candidate first shots in descending ten-point bands of their playability scores. This heuristic gives priority to shots that are relatively easy to execute.

During the recursive evaluation of a candidate strategy, let $c$ denote the total weight of branches that have successfully completed the clearance and $u$ the total weight of unresolved branches. Since each successful clearance receives 100 points, the unresolved branches can contribute at most $100u$ additional points. The clearance strategy score is therefore bounded by
\begin{equation}
 100c\leq C\leq100(c+u).
 \label{bound}
\end{equation}

If the upper bound of a candidate cannot exceed the best completed strategy score in the same band, the remaining branches of that candidate are pruned~\cite{land1960}, as illustrated in Fig.~\ref{window}(c).

The planner returns the highest-scoring retained strategy in the first playability band containing a positive strategy score. This selection rule reduces the number of candidates evaluated but may exclude higher-scoring strategies in lower playability bands.

For the four-shot search on layout A, the planner evaluated three of the seven candidate first shots in the band $80\leq S<90$ and pruned the remaining four.

\subsubsection{Parallel Evaluation}
The computational workload associated with candidate
shot evaluation is distributed across multiple
worker processes, as illustrated in
Fig.~\ref{window}(d). Each worker evaluates its
assigned candidates and returns the corresponding
results. The planner aggregates these results before
selecting the recommended shot.

This parallel implementation allows the computational workload to be distributed across multiple processors and supports deployment on cloud computing platforms with different computational resources.

\section{Evaluation}

\subsection{Experimental Setup and Evaluation Metrics}

We conducted simulation experiments to evaluate the quality of the clearance strategies generated by the proposed algorithm and the computational cost of obtaining them. We examined the effect of the look-ahead depth on strategy scores and search time, compared computational performance across different hardware platforms and investigated how variations in the final cue-ball position affect subsequent shot selections.

\begin{figure*}[t]
\centering
\includegraphics[width=\textwidth]{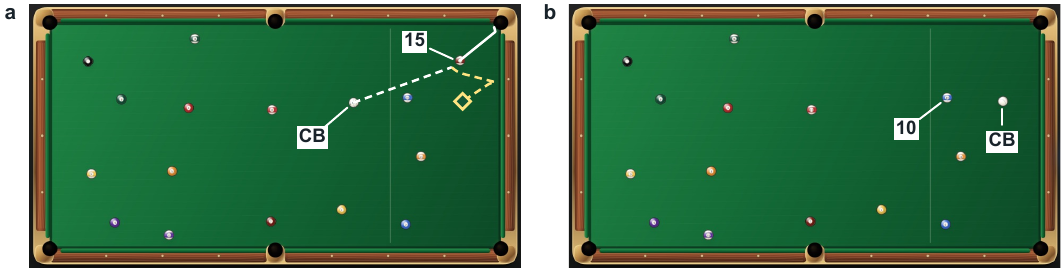}
\caption{Simulator replay of the first shot on layout A at the planned speed. (a) The 15-ball travels to the upper-right corner pocket. The cue ball rebounds from the right cushion and stops at the yellow diamond. (b) The resulting table layout for the shot on the 10-ball.}
\label{replay}
\end{figure*}

All experiments used the same 16-ball layout, denoted by layout A and illustrated in Fig.~\ref{replay}(a). We considered two look-ahead depths, $k=3$ and $k=4$. Both local runs used identical initial ball coordinates, physical parameters and execution weights. For each planned shot, we set $\varepsilon_\theta=0$ and varied only the initial cue-ball speed across the three execution outcomes defined in Section~III-E.

We evaluated the generated strategies using the following three measures.

\subsubsection{Clearance Strategy Score}

The quality of a complete strategy is measured by the clearance strategy score $C_\pi(s_0)$ defined in~(\ref{value}) and~(\ref{totalscore}). The score ranges from 0 to 100 points and accounts for the weighted continuation scores throughout the clearance. Higher scores indicate better performance under the specified execution error model.

\subsubsection{Computational Efficiency}

We recorded three measures of computational time for each run: the time required to find the first complete strategy with a positive score, the time at which the final returned strategy was first identified and the total search time. After finding the first complete strategy, the planner continued to evaluate candidates that could improve the current score.

\subsubsection{Shot Playability}

We used the playability score $S(s,a)$ defined in~(\ref{play}) to examine the geometric difficulty of individual shots along the recommended clearance route. This measure complements the overall clearance strategy score by identifying relatively difficult shots within a strategy.

\begin{table}[!ht]
\centering\footnotesize
\caption{Computing environments and worker processes}
\label{machines}
\setlength{\tabcolsep}{2pt}
\fontsize{7.5}{9}\selectfont
\begin{tabular*}{\linewidth}
{@{\extracolsep{\fill}}lccc@{}}
\toprule
 & Local & Alibaba Cloud ECS & Alibaba Cloud ECS\\
\midrule
Instance & MacBook Neo & ecs.c9ae.4xlarge & ecs.c9i.16xlarge\\
CPU & Apple A18 Pro & AMD EPYC Turin & Xeon Granite Rapids\\
Physical cores & 6 & 16 & 32\\
vCPUs & --- & 16 & 64\\
Memory & 8\,GB & 32\,GiB & 128\,GiB\\
OS & macOS & Ubuntu 26.04 & Ubuntu 26.04\\
Python & 3.14.5 & 3.14.4 & 3.14.4\\
Workers & 14 & 16 & 64\\
\bottomrule
\end{tabular*}
\par\smallskip\raggedright
The Apple A18 Pro features two performance cores
and four efficiency cores. Dashes indicate unrecorded
or inapplicable fields. Both ECS instances were located
in Shanghai zone F. Each was configured with a
20\,GiB ESSD PL0 disk and 5\,Mbps public bandwidth.
\end{table}

\begin{comment}
\begin{table}[!ht]
\centering\footnotesize
\caption{Computing environments and worker processes}
\label{machines}
\setlength{\tabcolsep}{2pt}
\fontsize{7.5}{9}\selectfont
\begin{tabular*}{\linewidth}{@{\extracolsep{\fill}}lccc@{}}
\toprule
 & Local & Alibaba Cloud ECS & Alibaba Cloud ECS\\
\midrule
Instance & Mac & ecs.c9ae.4xlarge & ecs.c9i.16xlarge\\
CPU family & --- & AMD EPYC Turin & Xeon Granite Rapids\\
Physical cores & --- & 16 & 32\\
vCPUs & --- & 16 & 64\\
Memory (GiB) & --- & 32 & 128\\
OS & macOS & Ubuntu 26.04 & Ubuntu 26.04\\
Python & --- & 3.14.4 & 3.14.4\\
Workers & 14 & 16 & 64\\
\bottomrule
\end{tabular*}
\par\smallskip\raggedright
Dashes indicate unrecorded or inapplicable fields. Both ECS instances were located in Shanghai zone F. Each was configured with a 20\,GiB ESSD PL0 disk and 5\,Mbps public bandwidth.
\end{table}
    
\end{comment}

The local experiments used 14 worker processes, with one run for each look-ahead depth. We also deployed the four-shot planner on two Alibaba Cloud Elastic Compute Service (ECS) instances. Table~\ref{machines} summarises the computing environments.

To examine the consistency of the simulation results, we developed a web-based replay system. For each locally generated strategy, we replayed the first shot at all three sampled speeds. In all six replays, the pocketing outcomes and final cue-ball coordinates matched the planner's records at the stored precision.

\subsection{Computational Efficiency and Strategy Quality}

Table~\ref{results} compares the computational efficiency and clearance strategy scores of the three-shot and four-shot planners on layout A.

\begin{table}[!ht]
\centering\footnotesize
\caption{Local search time and clearance strategy scores on layout A}
\label{results}
\setlength{\tabcolsep}{2pt}
\begin{tabular*}{\linewidth}{@{\extracolsep{\fill}}lrr@{}}
\toprule
Elapsed time (h:mm:ss) or score & $k=3$ & $k=4$\\
\midrule
Time to first complete strategy & 1:48:35 & \textbf{0:52:45}\\
Time to final returned strategy & 8:34:45 & \textbf{6:23:34}\\
Total search time & 9:49:04 & \textbf{8:53:05}\\
Clearance strategy score (points) & 96.08 & \textbf{97.07}\\
\bottomrule
\end{tabular*}
\end{table}

The four-shot planner completed the search in 8\,h 53\,min 5\,s, compared with 9\,h 49\,min 4\,s for the three-shot planner. This represents a reduction of 55\,min 59\,s, or 9.50\%. The time required to find the first complete strategy decreased by 51.42\%, from 1\,h 48\,min 35\,s to 52\,min 45\,s.

\begin{figure*}[t]
\centering
\includegraphics[width=\textwidth]{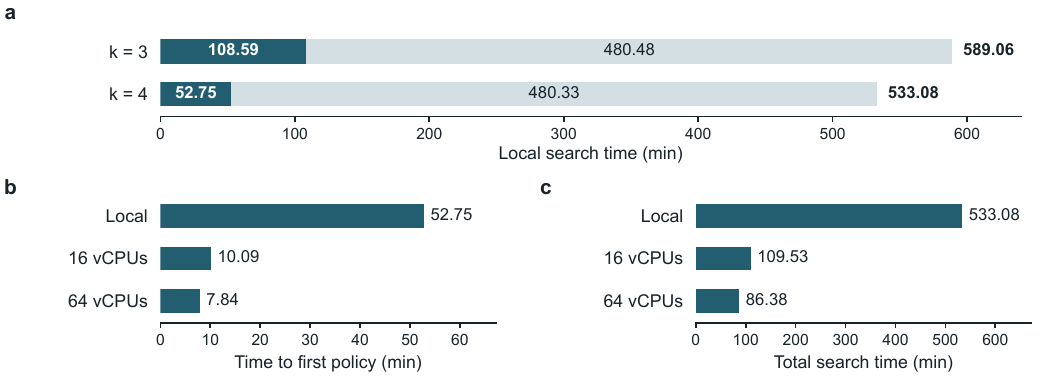}
\caption{Computational performance on layout A. (a) Local search times before and after the first complete strategy was found. For four-shot look-ahead, (b) compares the time to the first complete strategy and (c) compares the total search time across computing platforms. The time scales differ. Cloud search times exclude job submission and data transfer.}
\label{performance}
\end{figure*}

As illustrated in Fig.~\ref{performance}(a), most of the reduction in total search time occurred before the first complete strategy was found. Both planners subsequently spent approximately eight hours evaluating alternative strategies.

Both planners selected the 15-ball as the first target and recommended the upper-right corner pocket, an aiming angle of $340.30\degc$ and a high cue-tip position. The two recommended shots had the same playability score of 87.51 points. However, the three-shot planner selected the medium speed setting, whereas the four-shot planner selected the soft setting.

The resulting clearance strategy scores were 96.08 and 97.07 points, respectively, corresponding to an improvement of 0.99 points for the four-shot planner. The difference illustrates how two shots with identical geometric playability scores can lead to different clearance strategy scores through differences in cue-ball positioning and subsequent shot selection.

For the layout evaluated, the four-shot planner achieved a higher clearance strategy score and a shorter search time. Further experiments across different table layouts are required to determine how consistently these differences occur.

\subsection{Cloud Computing Performance}

To investigate the impact of computational resources on solution time, we deployed the four-shot planner on two cloud computing instances with 16 and 64 vCPUs, respectively. Both instances used the same initial table layout and planning parameters as the local four-shot experiment.

We define the computational speedup as
\begin{equation}
 R=\frac{T_{\mathrm{local}}}{T_{\mathrm{cloud}}},
 \label{speedup}
\end{equation}
where $T_{\mathrm{local}}$ and $T_{\mathrm{cloud}}$ denote the total search times on the local computer and the cloud instance, respectively.

As shown in Fig.~\ref{performance}, the local computer required 8\,h 53\,min 5\,s to complete the four-shot search. The 16-vCPU and 64-vCPU instances completed the same search in 1\,h 49\,min 32\,s and 1\,h 26\,min 23\,s, respectively. All three computing environments returned a clearance strategy score of 97.07 points.

The 64-vCPU instance achieved a speedup of \textbf{6.17$\times$} over the local computer. It produced its first complete strategy after 7\,min 51\,s and first identified the final returned strategy after approximately 1\,h 13\,min.

Including job submission and data transfer, the total elapsed times for the 16-vCPU and 64-vCPU instances were 1\,h 59\,min 3\,s and 1\,h 37\,min 57\,s, respectively.

The local computer and the two cloud instances
differed in processor architecture, core count,
memory capacity and number of worker processes.
The measured speedups therefore reflect the
combined effects of these computing configurations.

\subsection{Strategy Application and Case Study}

To illustrate how cue-ball positioning affects clearance planning, we examine the strategy generated by the four-shot planner for layout A. In particular, we investigate how small variations in the execution of the first shot affect the recommended actions for subsequent shots.

The planner recommends pocketing the 15-ball in the upper-right corner pocket using a soft shot with a high cue-tip position. As illustrated in Fig.~\ref{tree}, the 15-ball enters the intended pocket under all three speed outcomes. However, the cue ball comes to rest at three different positions, leading to different recommendations for the subsequent shots.

\begin{figure*}[t]
\centering
\includegraphics[width=.94\textwidth]{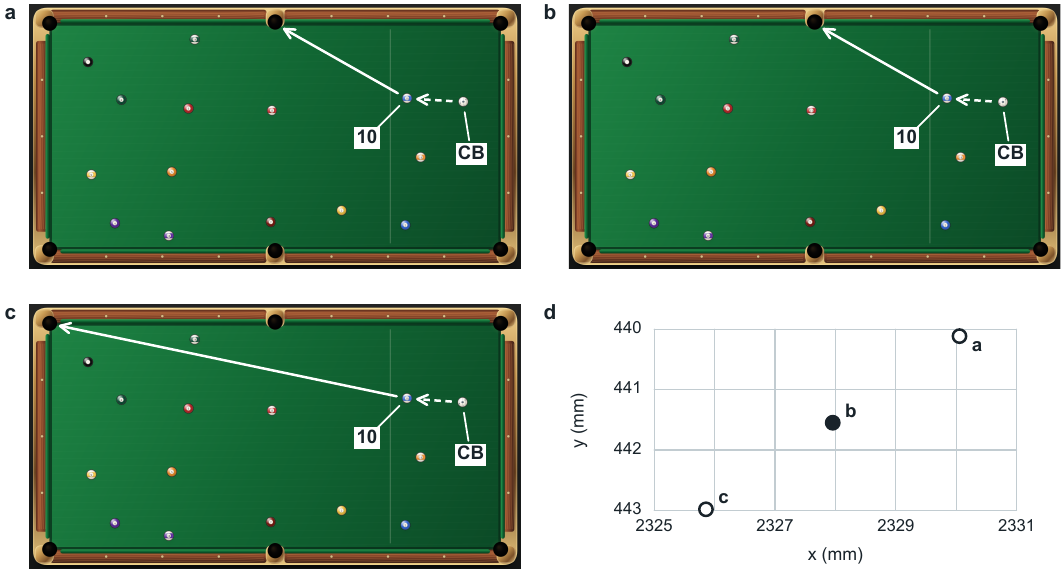}
\caption{Effect of the first-shot speed on subsequent shot selection. At the lower and nominal speeds (a, b), the planner recommends the upper side pocket for the 10-ball. At the higher speed (c), it recommends the upper-left corner pocket. Panel (d) shows the corresponding final cue-ball positions. The two extreme positions are 5.08\,mm apart.}
\label{case}
\end{figure*}

At the planned speed, the cue ball comes to rest at $(2327.96,441.55)$\,mm. The planner recommends a soft centre-ball shot at an aiming angle of $178.16\degc$ to pocket the 10-ball in the upper side pocket. At the lower sampled speed, the cue ball stops at $(2330.05,440.12)$\,mm. The recommended target ball, pocket, speed setting and cue-tip position remain unchanged, while the aiming angle is adjusted to $177.87\degc$. In both cases, the 11-ball is selected as the third target if the second shot is executed at its planned speed.

At the higher sampled speed, the cue ball stops at $(2325.86,442.98)$\,mm. Although the 10-ball remains the recommended target, the planner selects the upper-left corner pocket, a medium speed setting, a high cue-tip position and an aiming angle of $182.45\degc$. If the second shot is executed at its planned speed, the recommended third target changes from the 11-ball to the 9-ball.

The distance between the two extreme cue-ball positions, calculated using unrounded coordinates, is only 5.08\,mm. As illustrated in Fig.~\ref{case}, this small difference changes the recommended pocket, shot speed and cue-tip position for the second shot, as well as the target ball for the third shot.

The continuation scores associated with the lower, nominal and higher speed outcomes are 96.48, 95.32 and 100 points, respectively. Applying the corresponding execution weights yields an overall clearance strategy score of 97.07 points. This example illustrates the importance of predicting multiple possible cue-ball positions and evaluating their respective continuations when selecting a shot.

\begin{table}[!ht]
\centering\footnotesize
\caption{Nominal clearance route and individual shot playability scores for $k=4$}
\label{route}
\setlength{\tabcolsep}{2pt}
\begin{tabular*}{\linewidth}{@{\extracolsep{\fill}}rrclrr@{}}
\toprule
Shot & Ball & Pocket & Speed / tip & Aiming angle & $S$\\
\midrule
1&15&UR&Soft / high&$340.30\degc$&87.51\\
2&10&US&Soft / centre&$178.16\degc$&80.30\\
3&11&US&Medium / centre&$268.09\degc$&91.14\\
4&13&LR&Firm / low&$37.18\degc$&79.13\\
5&9&LL&Medium / high&$166.00\degc$&53.87\\
6&14&UL&Firm / low&$175.92\degc$&83.89\\
7&12&LL&Firm / high&$154.47\degc$&71.75\\
8&8&UL&Medium / low&$257.57\degc$&88.01\\
\bottomrule
\end{tabular*}
\end{table}

Table~\ref{route} presents the complete clearance route under nominal execution and the corresponding playability score of each shot. The fifth shot on the 9-ball has the lowest playability score of 53.87 points. The recommended high cue-tip position leaves the cue ball in a position from which the player can subsequently pocket the 14-ball.

The individual shot scores vary considerably along the nominal route. The clearance strategy score accounts for the subsequent table layouts and execution outcomes throughout the visit, providing an overall assessment of the recommended strategy.

\section{Discussion}

As illustrated in Fig.~\ref{case}, a difference of only
5.08\,mm in the final cue-ball position can lead to
different pocket selections and subsequent ball orders.
This observation highlights the importance of considering
execution uncertainty and adjusting clearance strategies
according to the resulting table layout. Although parallel
computation and cloud computing have reduced the search
time, further improvements in computational efficiency
are needed for practical applications.

\section{Conclusion and Future Work}

To the best of our knowledge, this is the first
computational study specifically addressing full-clearance
strategy planning in Chinese Eight-Ball billiards.
We proposed a decision support system and established
a mathematical framework incorporating shot difficulty
assessment, shot recommendation, execution uncertainty
modelling and clearance strategy scoring. On the table
layout evaluated, four-shot look-ahead achieved a
clearance strategy score of 97.07 points and reduced
the total search time by 9.50\% compared with three-shot
look-ahead. Future work will focus on further reducing
computational time and evaluating the proposed system
across a wider range of table layouts.

\newcommand{\BIBdecl}{\setlength{\itemsep}{.6pt}}
\bibliographystyle{IEEEtran}
\bibliography{heyball}

@misc{oca,author={{Olympic Council of Asia}},title={Billiards sports},howpublished={Ashgabat 2017},url={https://oca.asia/sports/info/12/93/?discipline_id=98}}

@misc{wcbs,author={{World Confederation of Billiards Sports}},title={Aim together. {For} the future of billiards sports},year={2021},month=sep,url={https://wcbs.sport/aim-together-for-the-future-of-billiards-sports/}}

@misc{history,author={Peter Clayworth},title={Billiards, snooker, pool and darts},howpublished={Te Ara, The Encyclopedia of New Zealand},url={https://teara.govt.nz/en/billiards-snooker-pool-and-darts/print}}

@misc{reach,author={{World Pool Association}},title={{World Pool Association} reports record global growth across 128 nations},year={2026},month=apr,url={https://wpapool.com/world-pool-association-reports-record-global-growth-across-128-nations/}}

@misc{access,author={{General Administration of Sport of China}},title={Prospects for professional {Chinese} pool (in {Chinese})},year={2015},month=jan,url={https://www.sport.gov.cn/n20001280/n20745751/n20767274/c22140513/content.html}}

@misc{market,author={{Henan Daily}},title={Why is {Chinese} eight-ball taking off again in {Zhengzhou Airport Economy Zone}? (in {Chinese})},year={2026},month=jul,url={https://www.zzhkgq.gov.cn/2026/07-11/3652016.html}}

@misc{wpa,
author={{World Pool-Billiard Association}},title={Rules of {Heyball}},year={2025},note={Effective Aug. 16, secs. 10--12, 17 and 20},url={https://wpapool.com/wp-content/uploads/2025/08/250816-Rules-of-Heyball.pdf}}

@misc{nine,author={{World Pool-Billiard Association}},title={Rules of Play},year={2025},note={Sec. 5, Nine-Ball},url={https://wpapool.com/wp-content/uploads/2025/10/2025.09.15-WPA-Rules-NP.pdf}}

@inproceedings{cuecard,author={Archibald, Christopher and Altman, Alon and Shoham, Yoav},title={Analysis of a Winning Computational Billiards Player},booktitle={Proc. 21st Int. Joint Conf. Artificial Intelligence},year={2009},pages={1377--1382},url={https://ijcai.org/proceedings/2009/231}}

@article{li,author={Li, Rui},title={Analysis of {Chinese Eight-Ball} Techniques and Tactics and Teaching Strategies},journal={Frontiers in Educational Research},volume={7},number={11},pages={51--56},year={2024},doi={10.25236/FER.2024.071109}}

@misc{tang,author={Tang, Hao},title={Billiards game strategy analysis method, system, terminal and storage medium},year={2021},note={{Chinese} patent application CN 113312997 A (in Chinese)},url={https://patents.google.com/patent/CN113312997A/zh}}

@inproceedings{dussault2006position,
  author = {Dussault, Jean-Pierre and Landry, Jean-Fran{\c c}ois},
  title = {Optimization of a Billiard Player -- Position Play},
  booktitle = {Advances in Computer Games},
  series = {Lecture Notes in Computer Science},
  volume = {4250}, pages = {263--272}, year = {2006},
  publisher = {Springer}, doi = {10.1007/11922155_20}
}

@article{leckie2005motion,
  author = {Leckie, Will and Greenspan, Michael},
  title = {Pool Physics Simulation by Event Prediction 1: Motion Transitions},
  journal = {ICGA Journal}, volume = {28}, number = {4},
  pages = {214--222}, year = {2005}, doi = {10.3233/ICG-2005-28403}
}

@article{leckie2006collisions,
  author = {Leckie, Will and Greenspan, Michael},
  title = {Pool Physics Simulation by Event Prediction 2: Collisions},
  journal = {ICGA Journal}, volume = {29}, number = {1},
  pages = {24--31}, year = {2006}, doi = {10.3233/ICG-2006-29103}
}

@article{mayne2000mpc,
  author = {Mayne, David Q. and Rawlings, James B. and Rao, Christopher V. and Scokaert, Pierre O. M.},
  title = {Constrained Model Predictive Control: Stability and Optimality},
  journal = {Automatica}, volume = {36}, number = {6}, pages = {789--814},
  year = {2000}, doi = {10.1016/S0005-1098(99)00214-9}
}

@inproceedings{macqueen1967,
  author = {MacQueen, James},
  title = {Some Methods for Classification and Analysis of Multivariate Observations},
  booktitle = {Proceedings of the Fifth Berkeley Symposium on Mathematical Statistics and Probability},
  volume = {1}, pages = {281--297}, publisher = {University of California Press},
  year = {1967}, url = {https://projecteuclid.org/euclid.bsmsp/1200512992}
}

@article{land1960,
  author = {Land, A. H. and Doig, A. G.},
  title = {An Automatic Method of Solving Discrete Programming Problems},
  journal = {Econometrica}, volume = {28}, number = {3}, pages = {497--520},
  year = {1960}, doi = {10.2307/1910129}
}

@article{smith2007,
  author={Smith, Michael}, title={{PickPocket}: A Computer Billiards Shark},
  journal={Artificial Intelligence}, volume={171},number={16--17},pages={1069--1091},year={2007},doi={10.1016/j.artint.2007.04.011}
}

@article{mathavan2010,
  author={Mathavan, S. and Jackson, M. R. and Parkin, R. M.},
  title={A Theoretical Analysis of Billiard Ball Dynamics under Cushion Impacts},
  journal={Proc. Inst. Mech. Eng. C, J. Mech. Eng. Sci.}, volume={224}, number={9},pages={1863--1873},year={2010},doi={10.1243/09544062JMES1964}
}

@misc{ihpa,
  author={{World Pool-Billiard Association}}, title={{IHPA}},
  url={https://wpapool.com/ihpa/}
}

@misc{icea,
  author={{World Pool-Billiard Association and International Chinese Eight-ball Association}},
  title={{WPA-ICEA} joint press statement}, year={2021}, month=apr,
  url={https://wcbs.sport/wpa-icea-joint-press-statement/}
}

@misc{pix,
  author={Schi{\o}tt, Jonas Myhre and Petersen, Viktor Sebastian and Papadopoulos, Dim P.},
  title={{pix2pockets}: Shot suggestions in {8-ball} pool from a single image in the wild},
  year={2025}, note={arXiv:2504.12045}, url={https://arxiv.org/abs/2504.12045}
}

@article{shih2012,
  author  = {Chihhsiong Shih and Chorng-Shiuh Koong and Pao-Ann Hsiung},
  title   = {Billiard Combat Modeling and Simulation Based on Optimal
             Cue Placement Control and Strategic Planning},
  journal = {Journal of Intelligent \& Robotic Systems},
  volume  = {67},
  number  = {1},
  pages   = {25--41},
  year    = {2012},
  doi     = {10.1007/s10846-011-9639-4}
}

@inproceedings{smith2006,
  author    = {Michael Smith},
  title     = {Running the Table: An {AI} for Computer Billiards},
  booktitle = {Proceedings of the 21st National Conference
               on Artificial Intelligence (AAAI)},
  pages     = {994--999},
  year      = {2006},
  publisher = {AAAI Press}
}

@inproceedings{zhang2022,
  author    = {Qianru Zhang and Zheng Wang and Cheng Long
               and Siu-Ming Yiu},
  title     = {On Predicting and Generating a Good Break Shot
               in Billiards Sports},
  booktitle = {Proceedings of the 2022 SIAM International
               Conference on Data Mining (SDM)},
  pages     = {109--117},
  year      = {2022},
  publisher = {SIAM},
  doi       = {10.1137/1.9781611977172.13}
}

@article{zhang2024,
  author  = {Qianru Zhang and Zheng Wang and Cheng Long
             and Siu-Ming Yiu},
  title   = {Billiards Sports Analytics: Datasets and Tasks},
  journal = {ACM Transactions on Knowledge Discovery from Data},
  volume  = {18},
  number  = {9},
  pages   = {218:1--218:27},
  year    = {2024},
  doi     = {10.1145/3686804}
}

@inproceedings{cuetip,
  author    = {Sean Memery and Kevin Denamgana{\"i}
               and Jiaxin Zhang and Zehai Tu
               and Yiwen Guo and Kartic Subr},
  title     = {{CueTip}: An Interactive and Explainable
               Physics-aware Pool Assistant},
  booktitle = {ACM SIGGRAPH 2025 Conference Papers},
  pages     = {86:1--86:11},
  year      = {2025},
  publisher = {ACM},
  doi       = {10.1145/3721238.3730742}
}

@misc{poolbot,
  author       = {Haotian Meng and Ting Huang and Mingju Gao
                  and Hao Tang},
  title        = {{PoolBot}: A Humanoid Robot for Playing
                  Complete Racks of Pool},
  year         = {2026},
  howpublished = {arXiv preprint arXiv:2612.01696},
  url          = {https://arxiv.org/abs/2612.01696}
}

\end{document}